\documentclass[10pt,twocolumn,letterpaper]{article}

 \usepackage[pagenumbers]{cvpr} % To force page numbers, e.g. for an arXiv version

\definecolor{cvprblue}{rgb}{0.21,0.49,0.74}
\usepackage[pagebackref,breaklinks,colorlinks,allcolors=cvprblue]{hyperref}

\usepackage{multirow}
\usepackage{makecell}
\usepackage{color}

\usepackage{booktabs,multirow,tabularx,colortbl}

\usepackage{placeins}
\usepackage{balance}

\def\confName{CVPR}
\def\confYear{2027}

\title{From Understanding to Recommendation: Benchmarking and Empowering Multimodal Large Language Models for Portrait Photography}

\author{Zhichao Yang\textsuperscript{1}\footnotemark[2] , Tianjiao Gu\textsuperscript{1}\footnotemark[2] , Zhixuan Yan$^1$, Leida Li$^1$\footnotemark[1], Xiangfei Sheng$^1$, \\ Pengfei Chen$^1$, and Giuseppe Valenzise\textsuperscript{2}\\
	\normalsize $^1$School of Artificial Intelligence, Xidian University, $^2$Université Paris-Saclay, CNRS \\ 
	\normalsize \href{https://github.com/yzc-ippl/PortraitBench}{\normalsize \texttt{https://github.com/yzc-ippl/PortraitBench}}
}

\begin{document}

%\maketitle
\twocolumn[{
	\renewcommand\twocolumn[1][]{#1}
	\maketitle
	\begin{center}
		\centering
		\includegraphics[width=\textwidth]{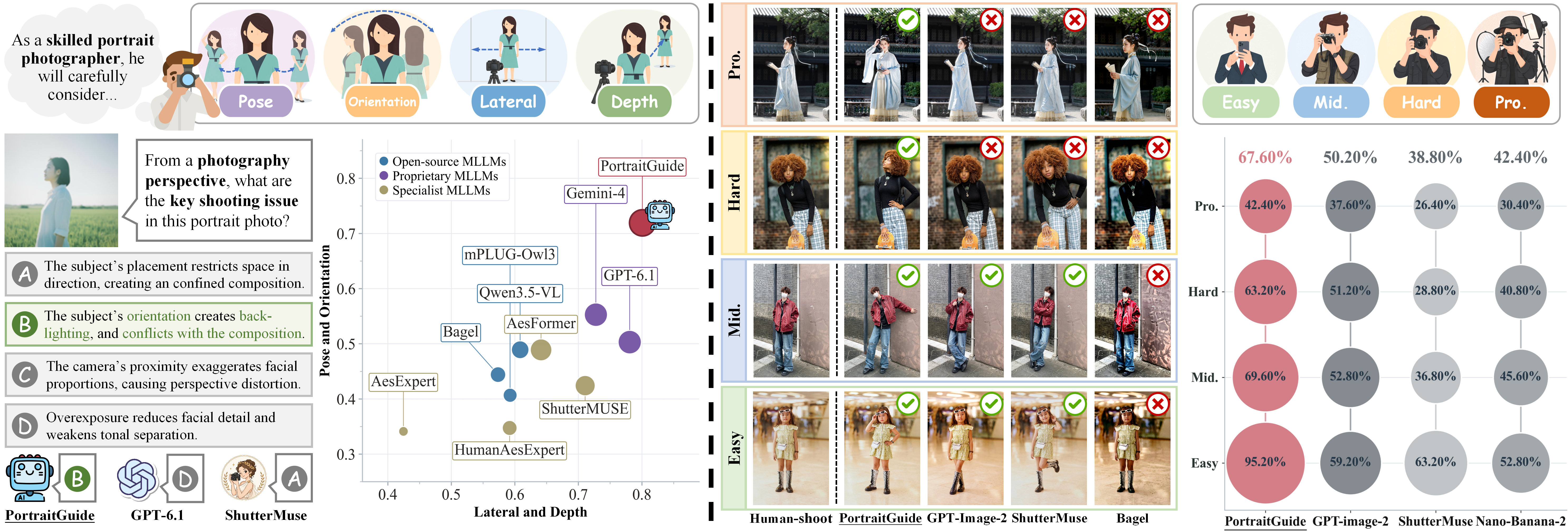}
		\captionof{figure}{\textbf{Can MLLMs serve as Portrait Photographers?} We introduce PortraitBench, a comprehensive benchmark for evaluating their capabilities against those of portrait photographers. It comprises two tasks: photographer-oriented portrait understanding through visual question answering (left), and shooting recommendation through hierarchical comparisons with photographer-captured portraits (right). We further present PortraitGuide, a novel photography assistant that achieves superior portrait-shooting understanding and recommendation.}
		\label{Fig1}
	\end{center}%
}]

\renewcommand{\thefootnote}{\fnsymbol{footnote}} %将脚注符号设置为fnsymbol类型，即特殊符号表示
\footnotetext[2]{Equal Contribution.} %对应脚注[1]
\footnotetext[1]{Corresponding Author.}
\renewcommand{\thefootnote}{\arabic{footnote}}

\begin{abstract}
Portrait photography is ubiquitous and has become an integral part of everyday life for recording moments and expressing emotions. Professional photographers can easily determine where to stand and how to pose by analyzing the shooting subject and environment, which is difficult for ordinary people. Recent advances in Multimodal Large Language Models (MLLMs) have demonstrated their potential for photography guidance. However, the extent to which advanced MLLMs lag behind professional photographers in portrait photography remains underexplored. To address the above challenges, we first contribute \textbf{PortraitBench}, a comprehensive benchmark for evaluating the capabilities of MLLMs in portrait photography \textbf{U}nderstanding and \textbf{R}ecommendation. Specifically, PortraitBench-U assesses the capability of photographer-oriented visual understanding using question answering, including pose, orientation, lateral displacement, and depth. PortraitBench-R measures the capability of shooting recommendation through hierarchical comparisons with photographer-captured portraits across different levels of shooting difficulty. Based on PortraitBench, we further propose \textbf{PortraitGuide}, a unified understand-then-recommend framework that delivers both concrete textual suggestions and intuitive visual reference for portrait photography. A conditional tokenization mechanism is designed to identify aesthetic issues by considering subject physique and scene geometry, based on which a multi-objective generation scheme is proposed to derive posing and positioning recommendations. PortraitBench reveals the limitations of state-of-the-art MLLMs in portrait photography. Extensive experiments and comparisons also demonstrate the superiority of the proposed PortraitGuide.
\end{abstract}    
\section{Introduction}
\label{sec:intro}

Beautiful portrait photographs convey personality, emotion, and atmosphere, enriching personal experiences and social engagement across diverse contexts, including travel memories and social media sharing \cite{chahine2023image, liao2025humanaesexpert,pmlr-v306-du26c}. However, capturing aesthetically pleasing portraits relies on professional body-pose awareness and scene-understanding expertise, which are often ambiguous for ordinary people \cite{wilson2012facing,wong2024review,kahlon2025portraid}. With the rapid advancement of foundation models, endowing them with such photographic knowledge and thereby empowering amateurs with effective guidance during portrait capture is of significant value.

Recent advances in Multimodal Large Language Models (MLLMs) have enabled promising progress in automated photography guidance. Pioneer studies addressed general scenarios by providing composition recommendations, such as PhotoFramer \cite{you2026photoframer} and Venus \cite{Du_2026_CVPR}. More challenging portrait scenarios involving subject-environment interactions have also attracted attention. Laiti \textit{et al.} \cite{laiti2026take} introduced a novel task of memorability feedback and proposed MemCoach, which generates textual suggestions to enhance portrait memorability. Li \textit{et al.} \cite{li2026shuttermuse} developed ShutterMuse, training MLLMs to provide photographer- and subject-side guidance. Moreover, shooting assistance powered by proprietary models has emerged in commercial smartphones, such as the camera coach in Google's Pixel series \cite{google_camera_coach}.

While prior research offers valuable insights, it remains unclear to what extent advanced MLLMs lag behind professional photographers in portrait photography. Quantifying this gap is essential for assessing their practical utility and informing the development of future models. In this study, we contribute \textbf{PortraitBench}, a comprehensive benchmark for evaluating the capabilities of MLLMs in portrait photography understanding and recommendation, as illustrated in \cref{Fig1}. Skilled photographers can easily understand the shooting subjects and scenes, and then provide tailored advice on posing and positioning. Considering this, PortraitBench comprises two sub-tasks: (1) PortraitBench-U evaluates photographer-oriented visual understanding across fine-grained attributes, including pose, orientation, lateral displacement, and depth. Well-shot portraits are modified along the above dimensions, informed by aesthetic and compositional priors, to create \textit{degraded} counterparts for visual question answering. (2) PortraitBench-R assesses whether models can provide \textit{novel shooting ideas} through hierarchical comparisons across four difficulty levels: easy, medium, hard, and professional. Photographer-captured portraits, categorized according to subject interaction and shooting environment, are used as comparison targets.

Building on PortraitBench, we further present  \textbf{PortraitGuide}, a unified understand-then-recommend framework that empowers users with multimodal instructions for portrait photography. Specifically, we reconstruct the workflow for capturing aesthetically pleasing portraits by perturbing the subject in high-aesthetic portraits to simulate pre-shoot states. Textual interaction is then generated by diagnosing the simulated portrait and providing actionable feedback toward the corresponding reference portrait. Based on resulting triplets, PortraitGuide is first trained to analyze the subject and scene to identify possible aesthetic issues, incorporating a conditional tokenization mechanism to steer the model toward physique and geometry. Then, a multi-objective generation scheme is designed to investigate posing and positioning variations to produce both textual suggestion and visual references. 

The contributions of this work are three-fold:
\begin{itemize}
	\item We introduce PortraitBench, a dedicated benchmark for evaluating MLLMs against skilled photographers for portrait  photography. It comprehensively assesses the portrait understanding of fine-grained attributes, and measures shooting recommendation through hierarchical comparisons across varying difficulty levels.
	\item We propose PortraitGuide, a new framework that integrates conditional tokenization with multi-objective generation to learn subject physique and scene geometry, delivering multimodal instructions for portrait photography.
	\item We reveal fundamental limitations of current MLLMs in portrait photography understanding and recommendation through extensive experiments and comparative analyses, and demonstrate the superiority of PortraitGuide.
\end{itemize}

\section{Related Work}

\begin{figure*}[t]
	\centering
	\includegraphics[width=0.97\textwidth]{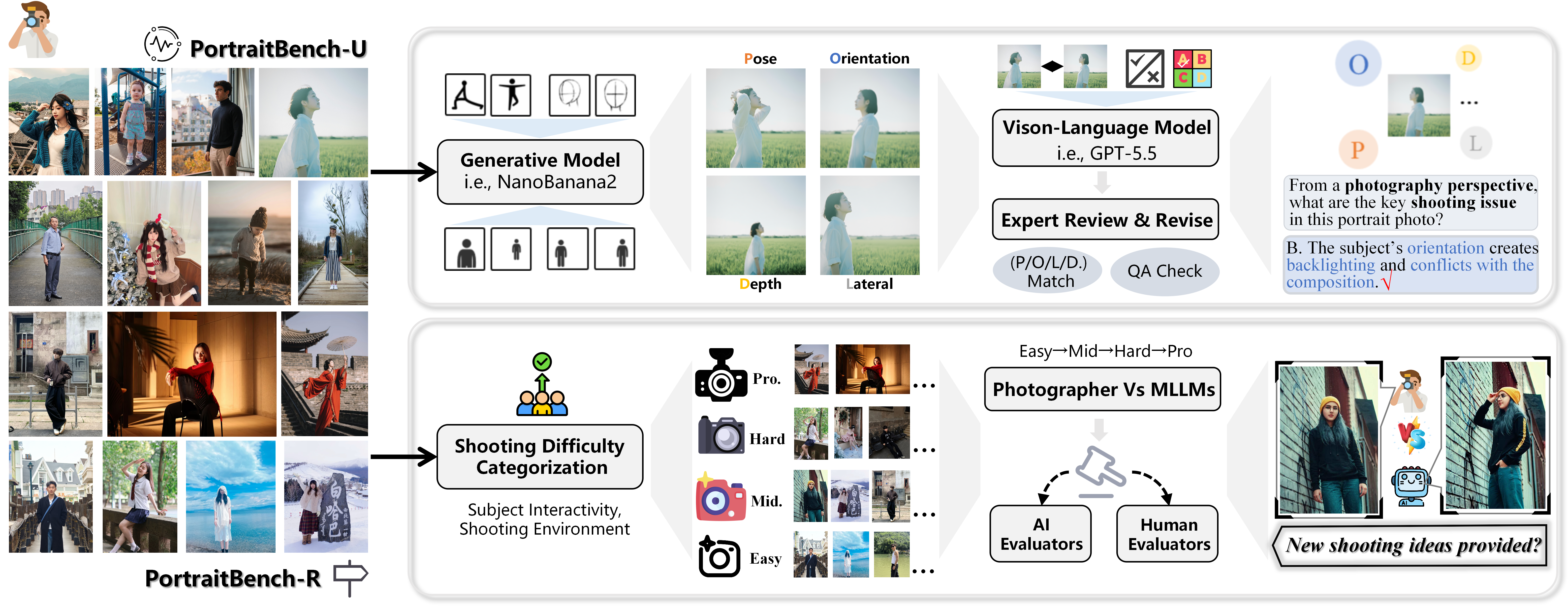}
	\caption{Overview of the construction pipeline for \textbf{PortraitBench}. PortraitBench-U: Portrait Understanding (top). Well-shot portraits are modified along pose, orientation, lateral placement, and depth. Photographer-oriented questions are generated for visual question answering. PortraitBench-R: Shooting Recommendation (bottom). Photographer-captured portraits are categorized by shooting difficulty and used as references. Hierarchical comparisons are performed to assess whether models can provide new shooting ideas.}
	\label{Fig2}
\end{figure*}

\subsection{Automated Photography Guidance}

Recent studies have leveraged the strong visual understanding and generation of foundation models to develop automated systems that provide photography guidance. You \textit{et al.} \cite{you2026photoframer} proposed PhotoFramer, improving composition instruction in unified MLLMs through multi-view data covering shifts, zooming-in, and view-change. Du \textit{et al.} \cite{Du_2026_CVPR} introduced Venus, equipping MLLMs with aesthetic guidance capabilities through progressively aesthetic questions and enabling aesthetic cropping via chain-of-thought rationales. They further proposed AesFormer \cite{pmlr-v306-du26c}, which improves photographic aesthetics through structural reconstruction while preserving subject identity and scene semantics.

More challenging portrait scenarios are also receiving increasing attention \cite{sha2026portraitcraft,kahlon2025portraid,wu2026q,jiang2026before}. Laiti \textit{et al.} \cite{laiti2026take} introduced a novel task of Memorability Feedback and proposed MemCoach, which generates textual suggestions for compositional or semantic modifications to enhance portrait memorability. Li \textit{et al.} \cite{li2026shuttermuse} developed ShutterMuse, training MLLMs for photographer-side composition decisions, alongside subject-side recommendations. These advances, together with increasingly capable foundation models such as the GPT series \cite{OpenAIGPT55}, underscore the urgent need to assess the extent to which these models lag behind professional portrait photographers. To bridge this gap, we build PortraitBench to comprehensively evaluate current MLLMs on portrait photography understanding and recommendation.

\subsection{Portrait Retouching and Generation}

Portrait-centric retouching and generation aim to modify input portraits for enhanced aesthetics \cite{su2024styleretoucher, 11344798, shafaei2021autoretouch}. Liang \textit{et al.} \cite{liang2021ppr10k} introduced PPR10K, the first large-scale portrait-retouching dataset, featuring high-resolution raw portraits, human-region masks, and three expert retouching versions. With the prevalence of diffusion models, instruction-based portrait generation have also rapidly evolved \cite{9699090, shi2024instantbooth, rombach2022high}. Li \textit{et al.} \cite{ li2024photomaker} presented PhotoMaker, an advanced personalized text-to-image generation approach for producing customized portraits. In this work, we propose PortraitGuide, which provides photography guidance for portrait capture, helping casual users take aesthetically pleasing portraits.

\section{PortraitBench}

The construction pipeline of PortraitBench is illustrated in \cref{Fig2}. Throughout the benchmark, we design multiple strategies to ensure diversity and reliability. The whole process consists of three stages: data collection, portrait understanding and shooting recommendation.

\begin{figure*}[t]
	\centering
	\includegraphics[width=0.97\textwidth]{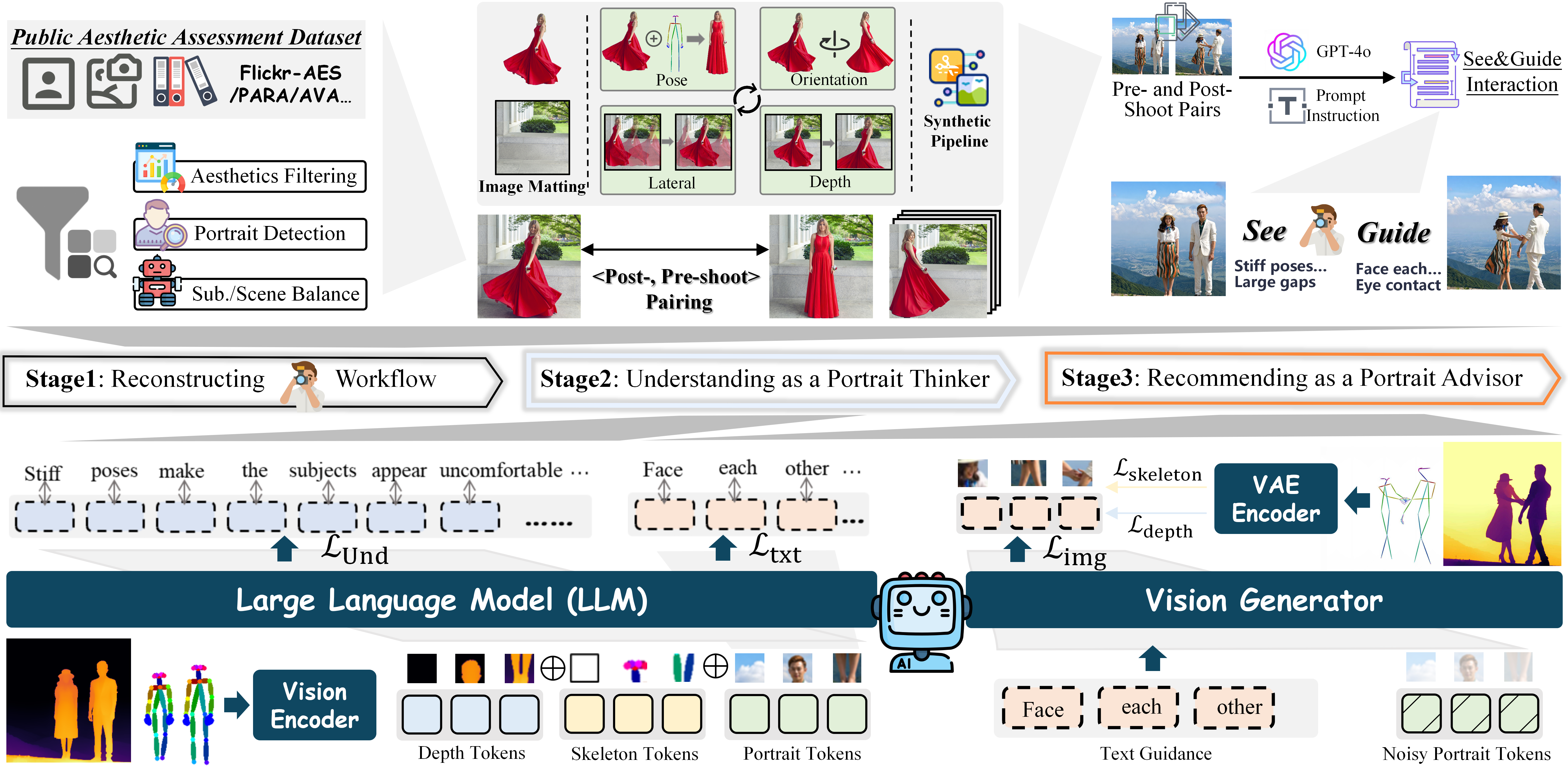}
	\caption{Overview of \textbf{PortraitGuide}. PortraitGuide adopts an understand-then-recommend paradigm trained on large-scale data that closely simulates portrait-photography scenarios. It consists of three stages: (1) reconstructing the workflow for capturing aesthetically pleasing portraits, (2) understanding as a Portrait Thinker via conditional tokenization of subject physique and scene geometry, and (3) recommending as a Portrait Advisor through multi-objective generation of both textual suggestions and visual references.}
	\label{Fig3}
\end{figure*}

\subsection{Data Collection}

Real-world portrait photographs provide natural references for evaluating photography capabilities. We first collected a large set of human-captured portraits from two sources: (1) crawling public photography websites, including Pexels \cite{Pexels} and Pixabay \cite{Pixabay}, where skilled photographers share high-quality work; and (2) purchasing privacy-free photographs from casual users to represent varying skill levels. During collection, we strictly excluded close-up headshots and images in which the portrait is not the primary subject, yielding 4,692 photographs. To ensure scene diversity and balance, we used Qwen2.5-VL-32B \cite{wu2025qwen} to annotate scene categories for all portraits following the Places365 \cite{zhou2017places} schema, comprising indoor, natural, and man-made macro-categories and subcategories such as living room and seaside. These photographs and annotations form the basis for constructing the PortraitBench-U: portrait understanding and PortraitBench-R: shooting recommendation.

\subsection{PortraitBench-U: Portrait Understanding}

In portrait photography, accurately understanding the subject and scene underpins positioning and posing recommendations. To evaluate this capability, we design a prompt-guided pipeline that modifies the collected portraits along four fine-grained attributes: pose, orientation, lateral placement, and depth. Specifically, for pose editing, we use DWPose \cite{yang2023effective} to extract skeletons from well-shot portraits and retrieve similar poses from a human-pose repository \cite{bonnet2024text} as editing reference. Orientation prompts guide controlled rotation across common views (front, side, and back). Lateral placement is controlled at five horizontal levels: far left, left, center, right, and far right, while depth prompts simulate front-to-back positioning variations. To ensure editing quality, we employ the advanced commercial model NanoBanana2 \cite{GoogleNanoBanana2}, followed by manual filtering to remove failed edits. Detailed prompts are included in the Appendix.

Conditioned on the edited portraits, we prompt the advanced vision-language model GPT-5.5 \cite{OpenAIGPT55} to generate visual question-answer pairs in single-choice and true-or-false formats, each targeting a single photographic attribute. For single-choice questions, we further instruct the model to generate plausible distractors based on either mismatched photographic attributes or basic visual properties, such as exposure and sharpness. Subsequently, three human experts with extensive photography experience review generated questions to ensure correctness and accurate labeling of attribute types. The final test set contains 3,000 question-answer pairs spanning 1,686 portraits, with approximately equal representation of the four attributes and a balanced distribution across indoor, natural, and man-made scenes.

\subsection{PortraitBench-R: Shooting Recommendation}

Photographer-captured portraits across different shooting difficulties provide ground-truth references for evaluating recommendation capabilities. We categorize the remaining portraits into four levels: easy, medium, hard, and professional, based on subject interaction and shooting environment. Subject interaction reflects how the subject's pose and positioning engage with the scenes, ranging from a straightforward standing pose at the easy level to expressive, emotion-conveying poses at the professional level. Shooting environment considers both the background and styling, ranging from casual everyday settings at the easy level to carefully staged commercial scenes at the professional level. Five photography enthusiasts participate in the classification, and only portraits with unanimous ratings are retained. To balance shooting difficulty and scene diversity, we curate a final test set of 500 portraits for PortraitBench-R, with equal distribution across the four difficulty levels.

Based on these portraits, we perform hierarchical comparisons to quantify recommendation capability. Following prior work \cite{you2026photoframer, pmlr-v306-du26c}, we employ both automated and human evaluators to assess whether MLLM-generated recommendations provide new shooting ideas, using the success rate as evaluation metric. Specifically, Gemini-4 \cite{GoogleGemini4} and GPT-6.1 \cite{OpenAIGPT61} serve as automated evaluators, and a recommendation is considered successful only when both evaluators reach the same judgment. Ten trained photography enthusiasts independently assess recommendation quality, with a recommendation deemed successful when it is judged effective by the majority. PortraitBench thus enables systematic evaluation of model proficiency in portrait understanding across multiple fine-grained attributes and in shooting recommendation across varying levels of shooting difficulty.

\section{PortraitGuide}
Building upon PortraitBench, we propose PortraitGuide, an understand-then-recommend framework that provides both concrete textual suggestions and intuitive visual reference for portrait photography. The pipeline is illustrated in \cref{Fig3}.

\noindent \textbf{Overall architecture.} Given a source image containing the photographed subject and scene, PortraitGuide learns the current framing and subject physique to generate multimodal instructions for appropriate adjustments to the subject's pose and position. PortraitGuide adopts Bagel \cite{deng2025emerging}, as its base architecture, comprising a ViT encoder $E_{vit}$ for visual understanding, a VAE generator $G_{vae}$ for visual generation, and a large language model $LLM_{\theta}$ for textual reasoning. To endow PortraitGuide with photographic expertise, we first construct large-scale data that emulates the workflow of portrait photographers in capturing high-aesthetic portraits. Then, a conditional tokenization mechanism is designed to steer the model toward subject physique and scene geometry, followed by a multi-objective generation scheme to derive multimodal instructions.

\subsection{Reconstructing the Photography Workflow}

A visually appealing portrait reflects a photographer's expertise. To distill the body-pose awareness and scene understanding embodied in high-aesthetic portraits, we reconstruct the workflow for capturing aesthetically pleasing portraits. The data are sourced from public aesthetic assessment datasets, e.g., PARA \cite{yang2022personalized}. \textit{Aesthetic Filtering} removes low-aesthetic images based on their annotations, followed by \textit{Portrait Detection} with YOLOv11 \cite{redmon2016you} to retain images with salient human subjects. To accommodate diverse portrait-photography scenarios, each filtered portrait is annotated using Qwen2.5-VL-32B \cite{wu2025qwen} for \textit{Subject/Scene Balance}. Subject labels cover age group (child, adult, and elderly) and headcount (single, couple, and group), while scene labels also follow the Places365 schema \cite{zhou2017places}. Considering both subject and scene distributions, the final collection contains 9,796 portrait photographs.

With the high-aesthetic post-shoot portraits, we design an automated synthesis pipeline to reconstruct pre-shoot states and simulate interactive portrait-photography workflows. Specifically, the subject is segmented with SAM \cite{kirillov2023segment}, transformed along pose, orientation, lateral placement, and depth using the open-source Qwen-Image-Edit \cite{wu2025qwen}, and then recomposited with the background to obtain pre-shoot portraits. This process yields 106,038 portrait pairs $ \left \langle I_{Pre}, I_{Post} \right \rangle $. We then use GPT-4o \cite{achiam2023gpt} to generate textual interactions that closely mimic the workflow of portrait photographers, who first analyze the scene and subject and then guide the subject toward a visually pleasing portrait. The model is instructed to describe the subject's posture and positioning issues in $I_{Pre}$ by referencing $I_{Post}$, forming $T_{See}$. The guidance text $T_{Guide}$ is generated by prompting the model to elaborate on how to transform the pre-shoot portrait into the corresponding post-shoot portrait. The resulting triplets, $ \left \langle I_{Pre},\left ( T_{See}, T_{Guide} \right ),  I_{Post} \right \rangle $ establish a solid data foundation for training PortraitGuide.

\subsection{Understanding as a Portrait Thinker}

Given a portrait, photographers assess subject physique and scene geometry to determine whether the pose harmonizes with the surroundings and the positioning is compositionally balanced. To equip PortraitGuide with this capability, we design a conditional tokenization mechanism that encodes physical and geometric cues into visual representations. Given a pre-shoot portrait $I_{Pre}$, we extract the subject skeleton $ I_{S}$ \cite{yang2023effective} and scene depth $ I_{D}$ \cite{lin2025depth}, respectively. The former captures key joints and skeletal structure, while the latter encodes spatial relationships among scene elements. A shared visual encoder maps these inputs into aligned token sequences $\mathbf{v}_{pre}$, $\mathbf{v}_{s}$, and $\mathbf{v}_{d}$, which are fused through element-wise addition:
\begin{equation}
	\mathbf{v}_{pre}, \mathbf{v}_{s}, \mathbf{v}_{d}= E_{vit}( I_{Pre}, I_{S}, I_{D}),
\end{equation}
\begin{equation}
	\mathbf{v}_{con} = \mathcal{F} \left \{ \mathbf{v}_{pre}, \mathbf{v}_{s}, \mathbf{v}_{d} \right \}= \left [ \mathbf{x}_{1}+\mathbf{y}_{1}+\mathbf{z}_{1},...   \right ],
\end{equation}
where $\mathbf{x}, \mathbf{y}, \mathbf{z}$ denote discretized portrait, skeleton and depth token, respectively, and $ \mathcal{F}\left ( \cdot  \right ) $ denotes the fusion operation. $\mathbf{v}_{con}$ is the conditionally fused token sequence that encodes both subject skeleton and scene depth.

With the resulting $\mathbf{v}_{con}$, the language model $LLM_{\theta}$ autoregressively generates the understanding description through next-token prediction. The model is trained by minimizing the cross-entropy loss between the predicted text $\hat{T}_{See}$ and ground‑truth $T_{See}$:
\begin{equation}
	\hat{T}_{\mathrm{See}}
	=
	\left\{
	\underset{}{\arg\max}\;
	p_{\theta}\!\left(
	\hat{T}_{\mathrm{See}}^{i} \mid
	\hat{T}_{\mathrm{See}}^{<i},
	\mathbf{v}_{\mathrm{con}}
	\right)
	\right\}_{i=1}^{|\hat{T}_{\mathrm{See}}|},
\end{equation}
\begin{equation}
	\mathcal{L}_{Und}=-\sum_{i=1}^{\left | T_{See}  \right | }  \log_{}{p_{\theta}\left ( T_{See}^{i}| {T}_{See}^{<i}, \mathbf{v}_{con} \right ) },
\end{equation}
where $\hat{T}_{See}^{<i}$ represents previously generated tokens, $T_{See}^{i}$ denotes the $i$-th ground‑truth token, and $\mathcal{L}_{Und}$ serves as the loss function for parameter optimization.

\begin{table*}[t]
	\centering
	\caption{Performance comparison of photographer-oriented visual understanding on PortraitBench-U. Results are reported across fine-grained attributes: Orientation, Pose, Lateral placement and Depth, for both True/False and Single Choice question. \textit{Accuracy} as metric.}
	\label{Tab:1}
	\small
%	\resizebox{.97\textwidth}{!}{
	\setlength{\tabcolsep}{3pt}
	\renewcommand{\arraystretch}{1}
	\begin{tabularx}{\textwidth}{ll*{9}{>{\raggedleft\arraybackslash}X}}
		\toprule
		\multirow{2}{*}{\textbf{Model type}} & \multirow{2}{*}{\textbf{Model Name}}
		& \multicolumn{4}{c}{\textbf{True/False Question (TF)}}
		& \multicolumn{4}{c}{\textbf{Single Choice Question (SC)}}
		& \multirow{2}{*}{\textbf{Overall}} \\
		\cmidrule(lr){3-6}\cmidrule(lr){7-10}
		& & \textit{Orient.} & \textit{Pose} & \textit{Lateral} & \textit{Depth} & \textit{Orient.} & \textit{Pose} & \textit{Lateral} & \textit{Depth} & \\
		\midrule
		\midrule
		\multirow{4}{*}{Open-source} & InternVL3.5 \cite{wang2025internvl3} & 0.537 & 0.267 & 0.750 & 0.843 & 0.543 & 0.387 & 0.277 & 0.274 & 0.424 \\
		& mPLUG-Owl3 \cite{ye2024mplug} & 0.490 & 0.263 & 0.747 & 0.847 & 0.497 & 0.377 & 0.341 & 0.475 & 0.443 \\
		& Bagel \cite{deng2025emerging} & 0.477 & 0.270 & 0.750 & 0.843 & 0.643 & 0.387 & 0.440 & 0.341 & 0.470 \\
		& Qwen3.5-VL \cite{bai2023qwen} & 0.527 & 0.277 & 0.753 & 0.843 & 0.681 & 0.472 & 0.492 & 0.345 & 0.513 \\
		\midrule
		\multirow{6}{*}{Specialist} & AesExpert \cite{huang2024aesexpert} & 0.570 & 0.280 & 0.463 & 0.687 & 0.244 & 0.271 & 0.252 & 0.296 & 0.380 \\
		& HumanAesExpert \cite{liao2025humanaesexpert} & 0.480 & 0.277 & 0.693 & 0.823 & 0.450 & 0.183 & 0.434 & 0.417 & 0.458 \\
		& Q-Instruct \cite{wu2024q} & 0.473 & 0.263 & 0.750 & 0.837 & 0.271 & 0.419 & 0.220 & 0.350 & 0.428 \\
		& AesFormer \cite{pmlr-v306-du26c} & 0.480 & 0.270 & 0.753 & 0.840 & 0.681 & \underline{0.525} & 0.546 & 0.426 & 0.611 \\
		& MemCoach \cite{laiti2026take} & 0.457 & \underline{0.540} & 0.750 & 0.843 & 0.382 & 0.338 & 0.266 & 0.265 & 0.429 \\
		& ShutterMUSE \cite{li2026shuttermuse} & 0.473 & 0.263 & 0.790 & 0.843 & 0.553 & 0.408 & \underline{0.703} & 0.507 & 0.572 \\
		\midrule
		\multirow{3}{*}{Proprietary} & Claude-Sonnet-5.5 \cite{ClaudeSonnet55} & 0.537 & 0.337 & 0.810 & 0.813 & \underline{0.729} & 0.384 & 0.503 & 0.417 & 0.575 \\
		& Gemini-4 \cite{GoogleGemini4} & \underline{0.583} & 0.400 & 0.803 & 0.867 & 0.721 & 0.507 & \textbf{0.787} & 0.453 & 0.654 \\
		& GPT-6.1 \cite{OpenAIGPT61} & 0.537 & 0.340 & \underline{0.847} & \underline{0.870} & 0.656 & 0.479 & \textbf{0.787} & \underline{0.619} & \underline{0.656} \\
		\midrule
		\midrule
		\rowcolor[gray]{0.94}
		\multicolumn{2}{l}{\textbf{PortraitGuide (Ours)}} & \textbf{0.850} & \textbf{0.583} & \textbf{0.850} & \textbf{0.890} & \textbf{0.764} & \textbf{0.680} & 0.687 & \textbf{0.776} & \textbf{0.742} \\
		\bottomrule
	\end{tabularx}
%}
\end{table*}

\subsection{Recommending as a Portrait Advisor}

Building on the learned photography understanding, PortraitGuide is further trained to generate textual suggestions and visual references aligned with the pose and position of the high-aesthetic post-shoot portrait. Given a pre-shoot portrait $ I_{Pre}$, the language model first generates textual instruction $\hat{r}_{T}$ autoregressively, after which the visual generator synthesizes a corresponding reference image $\hat{r}_{V}$:
\begin{equation}
	\hat{r}_{T} = LLM_{\theta}\left ( E_{vit}\left ( I_{Pre}  \right )   \right ),
\end{equation}
\begin{equation}
	\hat{r}_{V} = G_{vae}\left ( LLM_{\theta}\left ( \hat{r} _{T}    \right ),I_{Pre}  \right ).
\end{equation}

The textual reasoning process is optimized using a cross-entropy loss $\mathcal{L}_{txt}$ that aligns the generated instructions with the ground-truth guidance $T_{Guide}$. The visual generation process is optimized with an $\ell_1$ reconstruction loss $\mathcal{L}_{img}$ between the generated reference and the corresponding high-aesthetic portrait $ I_{Post}$:
\begin{equation}
	\mathcal{L}_{txt}=-\sum_{i=1}^{\left|T_{Guide }\right|} \log p_{\theta}\left(T_{Guide}^{i} \mid T_{Guide}^{<i}, \mathbf{v}_{pre}\right),
\end{equation}
\begin{equation}
	\mathcal{L}_{img}=\left\|\hat{r}_{V}-I_{Post}\right\|_{1}.
\end{equation}

To provide accurate references for subject posing and positioning, we also extract the key skeletal joint coordinates and depth values. Based on these extracted cues, the corresponding skeleton‑aligned loss $\mathcal{L}_{skeleton}$ and depth‑aligned loss $\mathcal{L}_{depth}$ are introduced as: 
\begin{equation}
	\mathcal{L}_{skeleton}=\left\| \mathbf{s}\left (\hat{r}_{V}  \right ) - \mathbf{s} \left ( I_{Post} \right ) \right\|_{1},
\end{equation}
\begin{equation}
	\mathcal{L}_{depth}=\left\|\mathbf{d}\left (\hat{r}_{V}  \right ) - \mathbf{d}\left ( I_{Post} \right ) \right\|_{1},
\end{equation}
where, $\mathbf{s}\left ( \cdot  \right )$, $\mathbf{d}\left ( \cdot  \right )$ represent the skeleton and depth extractors \cite{yang2023effective,lin2025depth}. Finally, the model is jointly optimized under a comprehensive objective $	\mathcal{L}_{Rec}$ that integrates text generation, visual reconstruction, and alignment constraints:
\begin{equation}
	\mathcal{L}_{Rec}= \mathcal{L}_{txt}+\mathcal{L}_{img}+ \lambda \cdot \left ( \mathcal{L}_{skeleton}+\mathcal{L}_{depth} \right ),
\end{equation}
where $\lambda $ is a balance coefficient. This multi‑objective generation scheme enables PortraitGuide to integrate textual and visual modalities, thereby generating coherent multimodal instructions for portrait photography. Through a combination of textual and visual cues, casual users can be guided to capture more visually pleasing portraits.

\begin{table*}[t]
	\centering
	\caption{Performance comparison of shooting recommendation on PortraitBench-R. Results are reported across four difficulty levels: Easy, Medium, Hard, and Professional, using automated evaluators (GPT-6.1 \cite{OpenAIGPT61}, Gemini-4 \cite{GoogleGemini4}) and human. \textit{Success Rate} as metric.}
	\label{Tab:2}
	\small
	\setlength{\tabcolsep}{3pt}
	\renewcommand{\arraystretch}{1}
	\begin{tabularx}{\textwidth}{ll*{10}{>{\raggedleft\arraybackslash}X}}
		\toprule
		\multirow{2}{*}{\textbf{Model type}} & \multirow{2}{*}{\textbf{Model Name}}
		& \multicolumn{5}{c}{\textbf{GPT-6.1 and Gemini-4}}
		& \multicolumn{5}{c}{\textbf{Human Judge}} \\
		\cmidrule(lr){3-7}\cmidrule(lr){8-12}
		& & \textit{Easy} & \textit{Mid.} & \textit{Hard} & \textit{Pro.} & \textbf{Avg} & \textit{Easy} & \textit{Mid.} & \textit{Hard} & \textit{Pro.} & \textbf{Avg} \\
		\midrule
		\midrule
		\multirow{4}{*}{Open-source} & Bagel \cite{deng2025emerging} & 0.000 & 0.000 & 0.016 & 0.000 & 0.004 & 0.000 & 0.000 & 0.008 & 0.000 & 0.002 \\
		& Qwen-Image-Edit \cite{wu2025qwen} & 0.024 & 0.024 & 0.016 & 0.008 & 0.018 & 0.024 & 0.008 & 0.000 & 0.000 & 0.008 \\
		& JoyAI-Image-Edit \cite{song2026joyai} & 0.080 & 0.072 & 0.064 & 0.032 & 0.062 & 0.032 & 0.016 & 0.008 & 0.000 & 0.014 \\
		& FireRed-Image-Edit \cite{team2026firered} & 0.376 & 0.384 & 0.352 & 0.312 & 0.356 & 0.272 & 0.256 & 0.272 & 0.192 & 0.248 \\
		\midrule
		\multirow{2}{*}{Specialist} & ShutterMUSE \cite{li2026shuttermuse} & \underline{0.760} & \underline{0.600} & 0.504 & 0.544 & \underline{0.602} & \underline{0.632} & 0.368 & 0.288 & 0.264 & 0.388 \\
		& MemCoach \cite{laiti2026take} & 0.512 & 0.592 & 0.552 & \underline{0.552} & 0.552 & 0.328 & 0.480 & 0.464 & \underline{0.400} & 0.418 \\
		\midrule
		\multirow{3}{*}{Proprietary} & Doubao-Seedream-4.5 \cite{seedream2025seedream} & 0.456 & 0.528 & 0.488 & 0.408 & 0.470 & 0.224 & 0.320 & 0.312 & 0.176 & 0.258 \\
		& Nano-Banana-2 \cite{GoogleNanoBanana2} & 0.528 & 0.496 & 0.408 & 0.400 & 0.458 & 0.528 & 0.456 & 0.408 & 0.304 & 0.424 \\
		& GPT-Image-2 \cite{GPTImage2} & 0.608 & 0.536 & \textbf{0.584} & \textbf{0.600} & 0.582 & 0.592 & \underline{0.528} & \underline{0.512} & 0.376 & \underline{0.502} \\
		\midrule
		\midrule
		\rowcolor[gray]{0.94}
		\multicolumn{2}{l}{\textbf{PortraitGuide (Ours)}} & \textbf{0.872} & \textbf{0.736} & \underline{0.560} & 0.496 & \textbf{0.666} & \textbf{0.952} & \textbf{0.696} & \textbf{0.632} & \textbf{0.424} & \textbf{0.676} \\
		\bottomrule
	\end{tabularx}
\end{table*}

\section{Experiments}

\subsection{Experimental Settings} 

\textbf{Implementation Details.} PortraitGuide adopts the unified model Bagel \cite{deng2025emerging} as base architecture. During the \textit{Understand} stage, the activated trainable parameters include the language model, the ViT encoder, and the latent projection layers. The model is optimized using the AdamW optimizer with a learning rate of 2e-5, a batch size of 6, and is trained for one epoch. During the \textit{Recommend} stage, the encoding parameters of the VAE generator are additionally activated for training. The same optimizer configuration is applied, and the model is trained for two epochs with a hyperparameter setting of $\lambda=0.1$. The training is conducted on six NVIDIA RTX PRO 6000 GPUs.

\noindent \textbf{Evaluation Setting.} We employ PortraitBench to evaluate the capability of MLLMs in portrait photography understanding and recommendation. PortraitBench-U assesses photographer-oriented visual understanding using \textit{Accuracy} across fine-grained photographic attributes: pose, orientation, lateral placement, and depth. PortraitBench-R measures shooting recommendation using \textit{Success Rate} across varying difficulty levels: easy, medium, hard, and professional. The comparison covers a broad range of open-source, specialist, and proprietary models.

\subsection{Performance Evaluation}

\textbf{Benchmark Results on PortraitBench-U.} We first compare PortraitGuide with state-of-the-art open‑source, specialist, and proprietary MLLMs in photographer‑oriented portrait understanding. Table \ref{Tab:1} lists the results across four portrait attributes: pose, orientation, lateral and depth, from which we have several key observations. First, interpreting portrait images from a photographer's perspective remains challenging. Among the evaluated attributes, pose understanding is particularly difficult, with most models showing limited performance on both True/False and Single Choice questions. Second, proprietary models \cite{GoogleGemini4,OpenAIGPT61} generally achieve stronger performance owing to their large‑scale training data and broader visual understanding capability. Specialist MLLMs \cite{pmlr-v306-du26c,li2026shuttermuse} equipped with aesthetic‑aware reasoning abilities exhibit moderate portrait understanding performance, while open‑source MLLMs \cite{bai2023qwen,deng2025emerging} show relatively weaker results. PortraitGuide achieves the best performance across nearly all evaluation settings, demonstrating its superiority in understanding of subject physique and scene geometry cues in portrait photography.

\noindent \textbf{Benchmark Results on PortraitBench-R.} \cref{Tab:2} lists the comparative results of PortraitGuide against existing models on shooting recommendation across four difficult levels: easy, medium, hard and professional. The results demonstrate that most models exhibit a significant decline in recommendation success rate as shooting difficulty increases. Particularly in the \textit{Pro.} scenario, the specialized shooting environment and subject styling make it difficult to generate effective recommendations. Among the compared models, GPT-Image-2 \cite{GPTImage2} demonstrates strong recommendation performance, while the specialist model ShutterMuse \cite{li2026shuttermuse} performs well at the Easy level but declines markedly as the difficulty increases. Notably, MemCoach \cite{laiti2026take}, which focuses on enhancing portrait memorability, achieves relatively strong performance at the \textit{Pro.} level. Under both automated and human evaluation, the proposed PortraitGuide achieves the best average performance, demonstrating its advantage in recommending subject posing and positioning.

\begin{table}[t]
	\centering
	\caption{Cross-dataset validation on MemBench \cite{laiti2026take}.}
	\label{Tab:3}
		\small
	\resizebox{.97\linewidth}{!}{
		\setlength{\tabcolsep}{3pt}
		\renewcommand{\arraystretch}{1}
		\begin{tabularx}{\columnwidth}{ll*{2}{>{\centering\arraybackslash}X}}
			\toprule
			\textbf{Model type} & \textbf{Model Name} & \textbf{IR} & \textbf{RM} \\
			\midrule
			\midrule
			\multirow{4}{*}{Open-source} & LLaVA-OV \cite{an2025llava} & 0.70 & 5.87 \\
			& Idefics3 \cite{laurenccon2024building} & 0.73 & 6.64 \\
			& Qwen2.5-VL \cite{bai2023qwen} & 0.68 & 4.26 \\
			& InternVL3.5 \cite{wang2025internvl3} & 0.73 & 5.47 \\
			\midrule
			\multirow{3}{*}{Specialist} & Q-Instruct \cite{wu2024q} & 0.73 & 5.31 \\
			& AesExpert \cite{huang2024aesexpert} & 0.73 & 6.67 \\
			& MemCoach \cite{laiti2026take} & 0.80 & 7.21 \\
			\midrule
			\midrule
			\rowcolor[gray]{0.94}
			\multicolumn{2}{l}{\textbf{PortraitGuide (Ours)}} & \textbf{0.88} & \textbf{9.65} \\
			\bottomrule
		\end{tabularx}
	}
\end{table}

\begin{table}[t]
	\centering
	\caption{Ablation study of PortraitGuide.}
	\label{Tab:4}
		\small
	\resizebox{.97\linewidth}{!}{
		\setlength{\tabcolsep}{3pt}
		\renewcommand{\arraystretch}{1}
		\begin{tabularx}{\columnwidth}{l*{2}{>{\centering\arraybackslash}X}}
			\toprule
			\textbf{Setting} & \textbf{PortraitBench-U} & \begin{tabular}[c]{@{}c@{}}\textbf{PortraitBench-R}\end{tabular} \\
			\midrule
			\midrule
			Bagel (Baseline) & 0.470 & 0.004 \\
			w/o Stage2: Und. & 0.436 & 0.322 \\
			w/o Stage3: Rec. & 0.686 & 0.190 \\
			\midrule
			w/o Sub. Skeleton & 0.708 & 0.484 \\
			w/o Sce. Depth & 0.714 & 0.466 \\
			w/o Sub. \& Sce. & 0.691 & 0.440 \\
			\midrule
			\midrule
			\rowcolor[gray]{0.94}
			\textbf{PortraitGuide} & \textbf{0.742} & \textbf{0.666} \\
			\bottomrule
		\end{tabularx}
	}
\end{table}

\begin{figure*}[t]
	\centering
	\includegraphics[width=\textwidth]{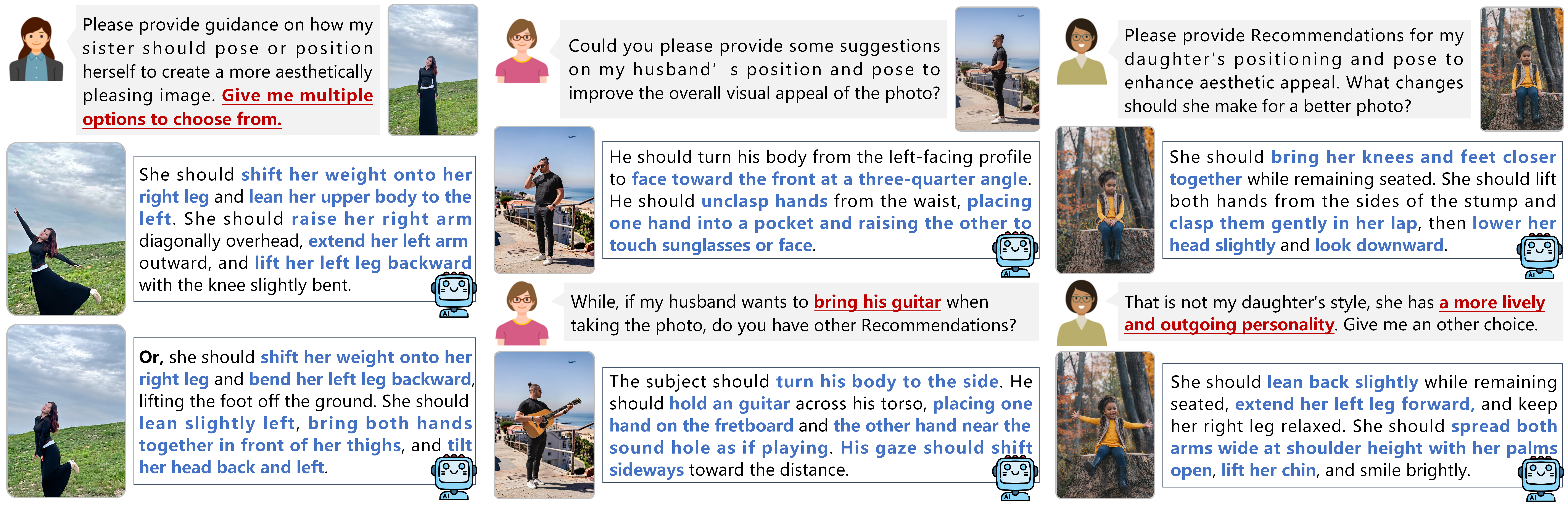}
	\caption{User-Adaptive Interaction. Left: multiple scene-aware portrait photography recommendations. Center: pose suggestions incorporating user-held props. Right: multi-turn refinement based on implicit preferences when the initial recommendation is unsatisfactory.}
	\label{Fig4}
\end{figure*}

\noindent \textbf{Generalization on MemBench.} Good portrait photography recommendations are naturally more memorable. We further conduct a cross-dataset evaluation on MemBench \cite{laiti2026take}, which assesses whether models can provide actionable feedback to enhance portrait memorability, as illustrated in \cref{Tab:3}. Following the evaluation protocol of MemCoach, we report the Improvement Ratio (IR), which measures the fraction of cases in which the recommended portrait is more memorable than the source image, and Relative Memorability (RM), which quantifies the relative improvement in portrait memorability scores computed by a pre-trained regressor \cite{laiti2026take}. PortraitGuide achieves the best performance on both metrics, demonstrating its strong generalization.

\subsection{Ablation Study}
We further conduct ablations to validate training strategy and model components of PortraitGuide, as listed in \cref{Tab:4}.

\noindent \textbf{Training Strategy.} We first evaluate PortraitGuide with isolated training (w/o Stage2: Und., and w/o Stage 3: Rec.). For PortraitBench-R, GPT-6.1 \cite{OpenAIGPT61} and Gemini-4 \cite{GoogleGemini4} judgments are adopted as the evaluation metric, given the labor‑intensive nature of human evaluation. The absence of stage-specific training leads to a clear performance degradation on the corresponding task. Compared with the Bagel \cite{deng2025emerging} (baseline), PortraitGuide achieves evident improvements, demonstrating the effectiveness of the sequential understand-then-recommend training strategy.

\noindent \textbf{Model Components.} We also evaluate component contributions via model variants (w/o Sub. Skeleton, w/o Sce. Depth and w/o Sub. \& Sce.) during tokenization and generation. Performance drops on both PortraitBench-U and PortraitBench-R demonstrate their value for portrait photography modeling. The larger drop in recommendation highlights the effectiveness of the multi-objective generation integrating skeleton and depth alignment constraints.

\subsection{Visual Analysis}

\noindent \textbf{Flexible User-Adaptive Interaction.} Beyond single-turn guidance, PortraitGuide supports flexible interactions tailored to user intent. In \cref{Fig4}, we explore three interesting modes: Diverse recommendations prompted by \textit{`Give me multiple options'}, Prop-integrated pose suggestions following \textit{`Bring his guitar'}, and Iterative refinement in response to \textit{`A more lively and outgoing personality'}. The resulting photography recommendations demonstrates that PortraitGuide possesses rich scene understanding and pose priors.

\begin{figure}[t]
	\centering
	\includegraphics[width=\linewidth]{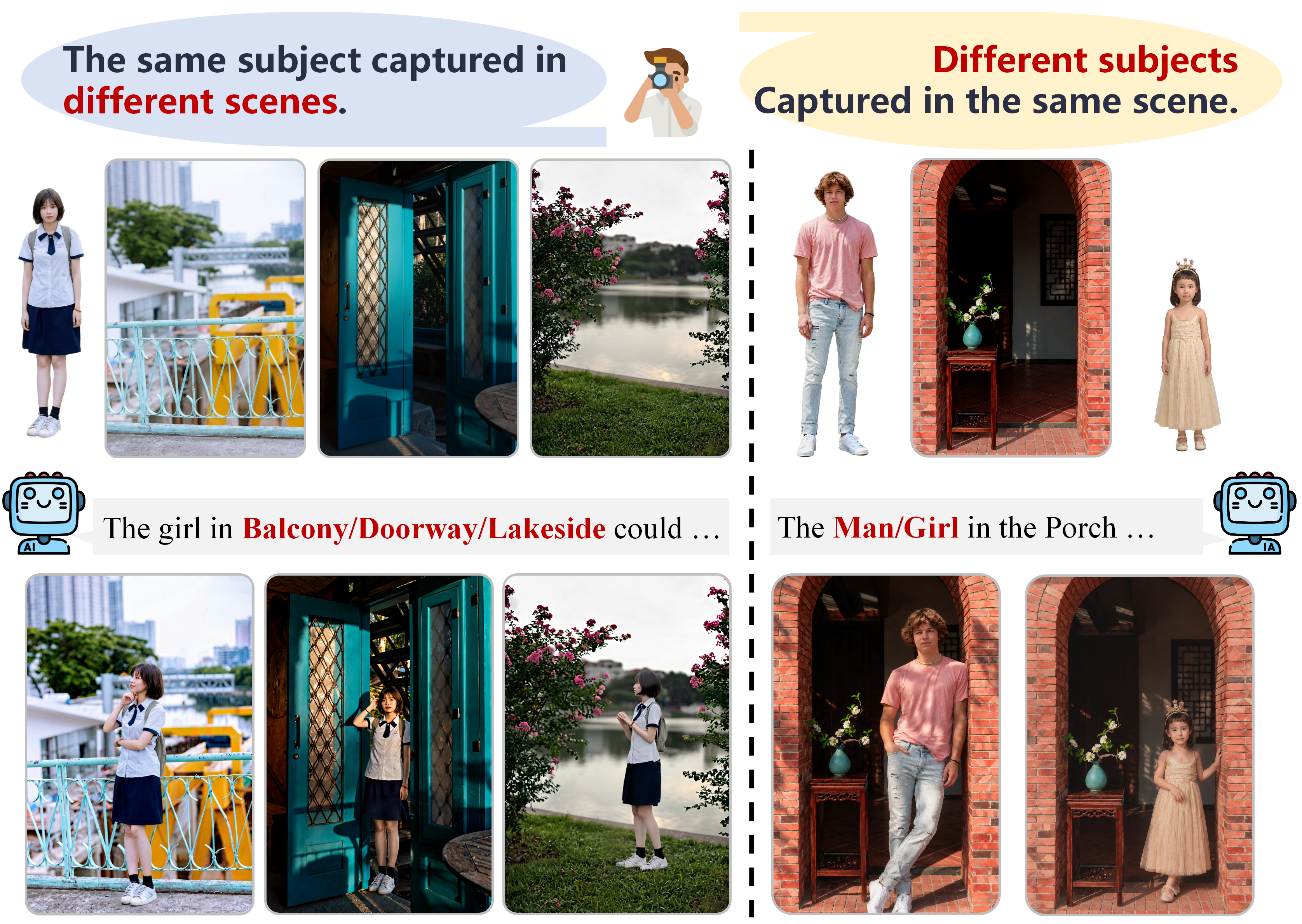}
	\caption{Subjects/Scenes Adaptation. Left: scene-aware guidance for the same subject across different scenes. Right: subject-specific recommendations for different subjects in the same scene.}
	\label{Fig5}
\end{figure}

\noindent \textbf{Diverse Subjects/Scenes Adaptation.} To assess the adaptability of PortraitGuide across different subjects and scenes, we conduct a qualitative analysis under two settings: \textit{Same subject captured in different scenes} and \textit{Different subjects captured in the same scene}, as illustrated in \cref{Fig5}. PortraitGuide can generate effective scene-aware and subject-specific photography recommendations by accounting for subject physique and scene geometry. These results demonstrate its adaptability to diverse portrait-shooting scenarios.

\section{Conclusion}

In this paper, we have conducted a comprehensive subjective and objective benchmark of MLLMs for portrait photography understanding and recommendation. We contribute PortraitBench, which evaluates photographer-oriented visual understanding and shooting recommendation. Experiments reveal that existing MLLMs remain limited in understanding subject posing and positioning, with their recommendations still far from skilled photographers. We have also proposed PortraitGuide, an understand-then-recommend framework that achieves superior portrait photography guidance. Despite encouraging results, integrating multimodal understanding and generation for photographic guidance remains an open challenge. We hope our contributions will inspire the community to rethink the problem with more technical approaches and broader perspectives.

\section*{LLM Usage Statement}
We used GPT-6.1-sol solely for grammar checking, language polishing, and wording refinement in the manuscript. No AI tool was used to directly generate the manuscript's substantive content, or create figures and visual materials.

{
    \small
    \bibliographystyle{ieeenat_fullname}
    \bibliography{main}

\begin{thebibliography}{50}
\providecommand{\natexlab}[1]{#1}
\providecommand{\url}[1]{\texttt{#1}}
\expandafter\ifx\csname urlstyle\endcsname\relax
  \providecommand{\doi}[1]{doi: #1}\else
  \providecommand{\doi}{doi: \begingroup \urlstyle{rm}\Url}\fi

\bibitem[Achiam et~al.(2023)Achiam, Adler, Agarwal, Ahmad, Akkaya, Aleman,
  Almeida, Altenschmidt, Altman, Anadkat, et~al.]{achiam2023gpt}
Josh Achiam, Steven Adler, Sandhini Agarwal, Lama Ahmad, Ilge Akkaya,
  Florencia~Leoni Aleman, Diogo Almeida, Janko Altenschmidt, Sam Altman,
  Shyamal Anadkat, et~al.
\newblock Gpt-4 technical report.
\newblock \emph{arXiv preprint arXiv:2303.08774}, 2023.

\bibitem[An et~al.(2025)An, Xie, Yang, Zhang, Zhao, Cheng, Wang, Xu, Chen, Zhu,
  et~al.]{an2025llava}
Xiang An, Yin Xie, Kaicheng Yang, Wenkang Zhang, Xiuwei Zhao, Zheng Cheng,
  Yirui Wang, Songcen Xu, Changrui Chen, Didi Zhu, et~al.
\newblock Llava-onevision-1.5: Fully open framework for democratized multimodal
  training.
\newblock \emph{arXiv preprint arXiv:2509.23661}, 2025.

\bibitem[{Anthropic}(2026)]{ClaudeSonnet55}
{Anthropic}.
\newblock Claude-sonnet-5.5 model, anthropic ai system documentation.
\newblock \url{https://www.anthropic.com/index/claude}, 2026.

\bibitem[Bai et~al.(2023)Bai, Bai, Chu, Cui, Dang, Deng, Fan, Ge, Han, Huang,
  et~al.]{bai2023qwen}
Jinze Bai, Shuai Bai, Yunfei Chu, Zeyu Cui, Kai Dang, Xiaodong Deng, Yang Fan,
  Wenbin Ge, Yu Han, Fei Huang, et~al.
\newblock Qwen technical report.
\newblock \emph{arXiv preprint arXiv:2309.16609}, 2023.

\bibitem[Bonnet et~al.(2024)Bonnet, Lee, Wertel, Tamano, Cizain, and
  Ducru]{bonnet2024text}
Cl{\'e}ment Bonnet, Ariel~N Lee, Franck Wertel, Antoine Tamano, Tanguy Cizain,
  and Pablo Ducru.
\newblock From text to pose to image: Improving diffusion model control and
  quality.
\newblock \emph{arXiv preprint arXiv:2411.12872}, 2024.

\bibitem[Chahine et~al.(2023)Chahine, Calarasanu, Garcia-Civiero, Cayla,
  Ferradans, and Ponce]{chahine2023image}
Nicolas Chahine, Stefania Calarasanu, Davide Garcia-Civiero, Theo Cayla, Sira
  Ferradans, and Jean Ponce.
\newblock An image quality assessment dataset for portraits.
\newblock In \emph{CVPR}, pages 9968--9978, 2023.

\bibitem[Deng et~al.(2025)Deng, Zhu, Li, Gou, Li, Wang, Zhong, Yu, Nie, Song,
  et~al.]{deng2025emerging}
Chaorui Deng, Deyao Zhu, Kunchang Li, Chenhui Gou, Feng Li, Zeyu Wang, Shu
  Zhong, Weihao Yu, Xiaonan Nie, Ziang Song, et~al.
\newblock Emerging properties in unified multimodal pretraining.
\newblock \emph{arXiv preprint arXiv:2505.14683}, 2025.

\bibitem[Du et~al.(2026{\natexlab{a}})Du, He, and Peng]{Du_2026_CVPR}
Tianxiang Du, Hulingxiao He, and Yuxin Peng.
\newblock Venus: Benchmarking and empowering multimodal large language models
  for aesthetic guidance and cropping.
\newblock In \emph{CVPR}, pages 37766--37776, 2026{\natexlab{a}}.

\bibitem[Du et~al.(2026{\natexlab{b}})Du, He, and Peng]{pmlr-v306-du26c}
Tianxiang Du, Hulingxiao He, and Yuxin Peng.
\newblock Aesformer: Transform everyday photos into beautiful memories.
\newblock In \emph{ICML}, pages 26443--26453, 2026{\natexlab{b}}.

\bibitem[{Google}(2026{\natexlab{a}})]{GoogleNanoBanana2}
{Google}.
\newblock Nano banana 2: Combining pro capabilities with lightning-fast speed.
\newblock
  \url{https://blog.google/innovation-and-ai/technology/ai/nano-banana-2/},
  2026{\natexlab{a}}.

\bibitem[{Google}(2026{\natexlab{b}})]{google_camera_coach}
{Google}.
\newblock Level up your photography skills with camera coach.
\newblock \url{https://store.google.com/us/magazine/camera-coach},
  2026{\natexlab{b}}.

\bibitem[{Google DeepMind}(2026)]{GoogleGemini4}
{Google DeepMind}.
\newblock Gemini 4 model, google ai and deepmind technical report.
\newblock \url{https://deepmind.google/technologies/gemini/}, 2026.

\bibitem[Huang et~al.(2026)Huang, Dong, Song, Chong, Tang, Zhou, Cheng, Chen,
  Li, Yan, Liao, and Liang]{11344798}
Jiehui Huang, Xiao Dong, Wenhui Song, Zheng Chong, Zhenchao Tang, Jun Zhou,
  Yuhao Cheng, Long Chen, Hanhui Li, Yiqiang Yan, Shengcai Liao, and Xiaodan
  Liang.
\newblock Consistentid: Portrait generation with multimodal fine-grained
  identity preserving.
\newblock \emph{IEEE TPAMI}, 48\penalty0 (5):\penalty0 5639--5654, 2026.

\bibitem[Huang et~al.(2024)Huang, Sheng, Yang, Yuan, Duan, Chen, Li, Lin, and
  Shi]{huang2024aesexpert}
Yipo Huang, Xiangfei Sheng, Zhichao Yang, Quan Yuan, Zhichao Duan, Pengfei
  Chen, Leida Li, Weisi Lin, and Guangming Shi.
\newblock Aesexpert: Towards multi-modality foundation model for image
  aesthetics perception.
\newblock In \emph{ACM MM}, pages 5911--5920, 2024.

\bibitem[Jiang and Chen(2026)]{jiang2026before}
Ruixiang Jiang and Chang~Wen Chen.
\newblock Before the shutter: Aesthetic and actionable portrait photography
  planning in 3d scenes.
\newblock \emph{arXiv preprint arXiv:2605.30318}, 2026.

\bibitem[Kahlon and Liang(2025)]{kahlon2025portraid}
Jaspal~Singh Kahlon and Gongbo Liang.
\newblock Portraid: An ai-driven portrait assistant for professional-quality
  image composition.
\newblock In \emph{Proceedings of the 2025 ACM Southeast Conference}, pages
  20--29, 2025.

\bibitem[Kirillov et~al.(2023)Kirillov, Mintun, Ravi, Mao, Rolland, Gustafson,
  Xiao, Whitehead, Berg, Lo, et~al.]{kirillov2023segment}
Alexander Kirillov, Eric Mintun, Nikhila Ravi, Hanzi Mao, Chloe Rolland, Laura
  Gustafson, Tete Xiao, Spencer Whitehead, Alexander~C Berg, Wan-Yen Lo, et~al.
\newblock Segment anything.
\newblock In \emph{ICCV}, pages 4015--4026, 2023.

\bibitem[Laiti et~al.(2026)Laiti, Talon, Staiano, and Ricci]{laiti2026take}
Francesco Laiti, Davide Talon, Jacopo Staiano, and Elisa Ricci.
\newblock How to take a memorable picture? empowering users with actionable
  feedback.
\newblock In \emph{CVPR}, pages 29738--29749, 2026.

\bibitem[Lauren{\c{c}}on et~al.(2024)Lauren{\c{c}}on, Marafioti, Sanh, and
  Tronchon]{laurenccon2024building}
Hugo Lauren{\c{c}}on, Andr{\'e}s Marafioti, Victor Sanh, and L{\'e}o Tronchon.
\newblock Building and better understanding vision-language models: insights
  and future directions.
\newblock \emph{arXiv preprint arXiv:2408.12637}, 2024.

\bibitem[Li et~al.(2026)Li, Fang, Hu, Cheng, Huang, Fan, Yu, and
  Ma]{li2026shuttermuse}
Jiayu Li, Yixiao Fang, Tianyu Hu, Wei Cheng, Ping Huang, Zheheng Fan, Gang Yu,
  and Xingjun Ma.
\newblock Shuttermuse: Capture-time photography guidance with mllms.
\newblock \emph{arXiv preprint arXiv:2606.25763}, 2026.

\bibitem[Li et~al.(2024)Li, Cao, Wang, Qi, Cheng, and Shan]{li2024photomaker}
Zhen Li, Mingdeng Cao, Xintao Wang, Zhongang Qi, Ming-Ming Cheng, and Ying
  Shan.
\newblock Photomaker: Customizing realistic human photos via stacked id
  embedding.
\newblock In \emph{CVPR}, pages 8640--8650, 2024.

\bibitem[Liang et~al.(2021)Liang, Zeng, Cui, Xie, and Zhang]{liang2021ppr10k}
Jie Liang, Hui Zeng, Miaomiao Cui, Xuansong Xie, and Lei Zhang.
\newblock Ppr10k: A large-scale portrait photo retouching dataset with
  human-region mask and group-level consistency.
\newblock In \emph{CVPR}, pages 653--661, 2021.

\bibitem[Liao et~al.(2025)Liao, Liu, Qin, Li, Wang, Wan, Zhang, Zeng, and
  Feng]{liao2025humanaesexpert}
Zhichao Liao, Xiaokun Liu, Wenyu Qin, Qingyu Li, Qiulin Wang, Pengfei Wan, Di
  Zhang, Long Zeng, and Pingfa Feng.
\newblock Humanaesexpert: Advancing a multi-modality foundation model for human
  image aesthetic assessment.
\newblock \emph{arXiv preprint arXiv:2503.23907}, 2025.

\bibitem[Lin et~al.(2025)Lin, Chen, Liew, Chen, Li, Shi, Feng, and
  Kang]{lin2025depth}
Haotong Lin, Sili Chen, Junhao Liew, Donny~Y Chen, Zhenyu Li, Guang Shi, Jiashi
  Feng, and Bingyi Kang.
\newblock Depth anything 3: Recovering the visual space from any views.
\newblock \emph{arXiv preprint arXiv:2511.10647}, 2025.

\bibitem[{OpenAI}(2026{\natexlab{a}})]{GPTImage2}
{OpenAI}.
\newblock Gpt-image-2: Multimodal image generation and editing model.
\newblock
  \url{https://openai.com/zh-Hans-CN/index/introducing-chatgpt-images-2-0/},
  2026{\natexlab{a}}.

\bibitem[{OpenAI}(2026{\natexlab{b}})]{OpenAIGPT55}
{OpenAI}.
\newblock Gpt-5.5 model, openai api documentation.
\newblock \url{https://developers.openai.com/api/docs/models/gpt-5.5},
  2026{\natexlab{b}}.

\bibitem[{OpenAI}(2026{\natexlab{c}})]{OpenAIGPT61}
{OpenAI}.
\newblock Gpt-6.1 model, openai api documentation.
\newblock \url{https://developers.openai.com/api/docs/models/gpt-6.1},
  2026{\natexlab{c}}.

\bibitem[{Pexels}()]{Pexels}
{Pexels}.
\newblock Pexels --- free stock photos and videos.
\newblock \url{https://www.pexels.com/}.

\bibitem[{Pixabay}()]{Pixabay}
{Pixabay}.
\newblock Pixabay --- free images and videos.
\newblock \url{https://pixabay.com/}.

\bibitem[Redmon et~al.(2016)Redmon, Divvala, Girshick, and
  Farhadi]{redmon2016you}
Joseph Redmon, Santosh Divvala, Ross Girshick, and Ali Farhadi.
\newblock You only look once: Unified, real-time object detection.
\newblock In \emph{CVPR}, pages 779--788, 2016.

\bibitem[Rombach et~al.(2022)Rombach, Blattmann, Lorenz, Esser, and
  Ommer]{rombach2022high}
Robin Rombach, Andreas Blattmann, Dominik Lorenz, Patrick Esser, and Bj{\"o}rn
  Ommer.
\newblock High-resolution image synthesis with latent diffusion models.
\newblock In \emph{CVPR}, pages 10684--10695, 2022.

\bibitem[Seedream et~al.(2025)Seedream, Chen, Gao, Gong, Guo, Guo, Guo, Hou,
  Huang, Huang, et~al.]{seedream2025seedream}
Team Seedream, Yunpeng Chen, Yu Gao, Lixue Gong, Meng Guo, Qiushan Guo, Zhiyao
  Guo, Xiaoxia Hou, Weilin Huang, Yixuan Huang, et~al.
\newblock Seedream 4.0: Toward next-generation multimodal image generation.
\newblock \emph{arXiv preprint arXiv:2509.20427}, 2025.

\bibitem[Sha et~al.(2026)Sha, Lou, Tang, Qu, Qu, Xia, Li, Liu, and
  Liu]{sha2026portraitcraft}
Yuyang Sha, Zijie Lou, Youyun Tang, Xiaochao Qu, Zheng Qu, Ben Xia, Haoxiang
  Li, Ting Liu, and Luoqi Liu.
\newblock Portraitcraft: A benchmark for portrait composition understanding and
  generation.
\newblock \emph{arXiv preprint arXiv:2604.03611}, 2026.

\bibitem[Shafaei et~al.(2021)Shafaei, Little, and
  Schmidt]{shafaei2021autoretouch}
Alireza Shafaei, James~J Little, and Mark Schmidt.
\newblock Autoretouch: Automatic professional face retouching.
\newblock In \emph{IEEE Win. Appli. Comput. Vis.}, pages 990--998, 2021.

\bibitem[Shi et~al.(2024)Shi, Xiong, Lin, and Jung]{shi2024instantbooth}
Jing Shi, Wei Xiong, Zhe Lin, and Hyun~Joon Jung.
\newblock Instantbooth: Personalized text-to-image generation without test-time
  finetuning.
\newblock In \emph{CVPR}, pages 8543--8552, 2024.

\bibitem[Song et~al.(2026)Song, Li, Ma, Tang, Wang, Zhang, Yang, Xiao, Liu,
  Zhang, et~al.]{song2026joyai}
Lin Song, Wenbo Li, Guoqing Ma, Wei Tang, Bo Wang, Yuan Zhang, Yijun Yang,
  Yicheng Xiao, Jianhui Liu, Yanbing Zhang, et~al.
\newblock Joyai-image: Awaking spatial intelligence in unified multimodal
  understanding and generation.
\newblock \emph{arXiv preprint arXiv:2605.04128}, 2026.

\bibitem[Su et~al.(2025)Su, Wang, Liu, Han, Fu, and Liao]{su2024styleretoucher}
Wanchao Su, Can Wang, Chen Liu, Fangzhou Han, Hongbo Fu, and Jing Liao.
\newblock Styleretoucher: Generalized portrait image retouching with gan
  priors.
\newblock \emph{IEEE TVCG}, 31\penalty0 (9):\penalty0 5089--5100, 2025.

\bibitem[Team et~al.(2026)Team, Qiao, Hui, Li, Wang, Song, Zhang, Li, Xiang,
  Wang, et~al.]{team2026firered}
Super~Intelligence Team, Changhao Qiao, Chao Hui, Chen Li, Cunzheng Wang, Dejia
  Song, Jiale Zhang, Jing Li, Qiang Xiang, Runqi Wang, et~al.
\newblock Firered-image-edit-1.0 technical report.
\newblock \emph{arXiv preprint arXiv:2602.13344}, 2026.

\bibitem[Wang et~al.(2025)Wang, Gao, Gu, Pu, Cui, Wei, Liu, Jing, Ye, Shao,
  et~al.]{wang2025internvl3}
Weiyun Wang, Zhangwei Gao, Lixin Gu, Hengjun Pu, Long Cui, Xingguang Wei,
  Zhaoyang Liu, Linglin Jing, Shenglong Ye, Jie Shao, et~al.
\newblock Internvl3. 5: Advancing open-source multimodal models in versatility,
  reasoning, and efficiency.
\newblock \emph{arXiv preprint arXiv:2508.18265}, 2025.

\bibitem[Wilson(2012)]{wilson2012facing}
Dawn~M Wilson.
\newblock Facing the camera: Self-portraits of photographers as artists.
\newblock \emph{The Journal of Aesthetics and Art Criticism}, 70\penalty0
  (1):\penalty0 55--66, 2012.

\bibitem[Wong and Patron(2024)]{wong2024review}
Yoong Wah~Alex Wong and Ernesto Carlos~Pujazon Patron.
\newblock A review of the interrelationships between painting, photography,
  facial recognition, and artificial intelligence technologies in portraiture
  aesthetics.
\newblock \emph{Athens Journal of Technology and Engineering}, 11\penalty0
  (2):\penalty0 167--186, 2024.

\bibitem[Wu et~al.(2025)Wu, Li, Zhou, Lin, Gao, Yan, Yin, Bai, Xu, Chen,
  et~al.]{wu2025qwen}
Chenfei Wu, Jiahao Li, Jingren Zhou, Junyang Lin, Kaiyuan Gao, Kun Yan,
  Sheng-ming Yin, Shuai Bai, Xiao Xu, Yilei Chen, et~al.
\newblock Qwen-image technical report.
\newblock \emph{arXiv preprint arXiv:2508.02324}, 2025.

\bibitem[Wu et~al.(2024)Wu, Zhang, Zhang, Chen, Liao, Wang, Xu, Li, Hou, Zhai,
  et~al.]{wu2024q}
Haoning Wu, Zicheng Zhang, Erli Zhang, Chaofeng Chen, Liang Liao, Annan Wang,
  Kaixin Xu, Chunyi Li, Jingwen Hou, Guangtao Zhai, et~al.
\newblock Q-instruct: Improving low-level visual abilities for multi-modality
  foundation models.
\newblock In \emph{CVPR}, pages 25490--25500, 2024.

\bibitem[Wu et~al.(2026)Wu, Li, Zhang, Jia, Li, Duan, Min, and Zhai]{wu2026q}
Sijing Wu, Yunhao Li, Zicheng Zhang, Qi Jia, Xinyue Li, Huiyu Duan, Xiongkuo
  Min, and Guangtao Zhai.
\newblock Q-bench-portrait: Benchmarking multimodal large language models on
  portrait image quality perception.
\newblock \emph{arXiv preprint arXiv:2601.18346}, 2026.

\bibitem[Yang et~al.(2022)Yang, Xu, Li, Qie, Li, Zhang, and
  Guo]{yang2022personalized}
Yuzhe Yang, Liwu Xu, Leida Li, Nan Qie, Yaqian Li, Peng Zhang, and Yandong Guo.
\newblock Personalized image aesthetics assessment with rich attributes.
\newblock In \emph{CVPR}, pages 19861--19869, 2022.

\bibitem[Yang et~al.(2023)Yang, Zeng, Yuan, and Li]{yang2023effective}
Zhendong Yang, Ailing Zeng, Chun Yuan, and Yu Li.
\newblock Effective whole-body pose estimation with two-stages distillation.
\newblock In \emph{Int. Conf. Comput. Vis. Worksh.}, pages 4212--4222. IEEE,
  2023.

\bibitem[Ye et~al.(2024)Ye, Xu, Liu, Hu, Yan, Qian, Zhang, Huang, and
  Zhou]{ye2024mplug}
Jiabo Ye, Haiyang Xu, Haowei Liu, Anwen Hu, Ming Yan, Qi Qian, Ji Zhang, Fei
  Huang, and Jingren Zhou.
\newblock mplug-owl3: Towards long image-sequence understanding in multi-modal
  large language models.
\newblock \emph{arXiv preprint arXiv:2408.04840}, 2024.

\bibitem[Yi et~al.(2023)Yi, Liu, Lai, and Rosin]{9699090}
Ran Yi, Yong-Jin Liu, Yu-Kun Lai, and Paul~L. Rosin.
\newblock Quality metric guided portrait line drawing generation from unpaired
  training data.
\newblock \emph{IEEE TPAMI}, 45\penalty0 (1):\penalty0 905--918, 2023.

\bibitem[You et~al.(2026)You, Wang, Zhang, Cai, Gu, Xue, Dong, and
  Zhang]{you2026photoframer}
Zhiyuan You, Ke Wang, He Zhang, Xin Cai, Jinjin Gu, Tianfan Xue, Chao Dong, and
  Zhoutong Zhang.
\newblock Photoframer: Multi-modal image composition instruction.
\newblock In \emph{CVPR}, pages 10197--10207, 2026.

\bibitem[Zhou et~al.(2017)Zhou, Lapedriza, Khosla, Oliva, and
  Torralba]{zhou2017places}
Bolei Zhou, Agata Lapedriza, Aditya Khosla, Aude Oliva, and Antonio Torralba.
\newblock Places: A 10 million image database for scene recognition.
\newblock \emph{IEEE TPAMI}, 40\penalty0 (6):\penalty0 1452--1464, 2017.

\end{thebibliography}
}


\end{document}